# SAR Pixel Transformation using Custom-Loss U-Net for Glacier Facies Segmentation

Bikash C Mahato, Gulab Singh

Center of Studies in Resources Engineering, IIT Bombay, Powai, Mumbai-400076

[1]204317004@iitb.ac.in

[2]gulab.singh@iitb.ac.in

***Abstract*— Glacier facies segmentation in Synthetic Aperture Radar (SAR) images is critical for monitoring glacier health in all-weather condition and understanding their response to climate change. SAR image segmentation is difficult due to high levels of coherent speckle noise, large within-class and small between-class variance in backscattering from glacier facies. Though U-Net models have revolutionized image segmentation by automating feature extraction, it’s training still suffers from lack of massive labelled and balanced dataset from glaciated region due to tough terrain and harsh weather conditions. To address this, we proposed a segmentation framework that, firstly learns to transforms pixels to a new representation, followed by pixel classification using a shallow feed-forward network. Our innovative approach of pixel transformation consists of a specialized U-Net model which is trained using contrastive loss calculated on pair of similar/dissimilar pixels randomly selected from pair of activation maps in a batch, to ensures that it learns to predict similar pixels close by and dissimilar ones are far apart in representation space. The model exhibited superior performance with an average accuracy of 99.42% and F1-Score of 0.96, when trained on limited and highly imbalanced dataset containing background, debris-cover and clean-ice pixels in the ratio of 68:1:7.**

## I. INTRODUCTION (*HEADING 1*)

Accurate mapping of glacier facies using periodic, fully polarized SAR image is extremely helpful to understand the dynamically changing environs in glacier region, as it provides synoptic coverage of snow-covered terrain almost in all-weather conditions. In addition, quad-polarization (i.e., VV, HH, HV, VH) offers significant advantages by providing scattering components (i.e., odd-bounce, even-bounce and volume scattering), leading to substantially improved segmentation accuracy. Dry snow contributes predominantly to volume scattering, and wet-show to surface scattering; however, rough ice-snow interface and presence of ice pipes and lenses increase double-bounce scattering.

SAR image is inherently degraded by multiplicative speckle noise due to coherent radar returns from multiple scatterers. Traditional ML-based approaches, requiring hand-crafted features (i.e., texture, intensity, etc.), fails to learn these complex patterns in SAR backscattering. However, there is no universally accepted method to perform feature engineering for image segmentation (Foivos I. D. et. al., 2020).

Various deep learning techniques fundamentally utilizes autoencoder to enhance representation learning across domains like image processing, anomaly detection, and generative modelling (Mienye & Swart, 2024). CNN has remarkable potential in analysis of medical images in different fields by extracting hierarchical features from images leading to improved diagnostic and accuracy (Mienye I. D. et. al., 2025). Success behind the CNN-based models lies in the fact that they provide end-to-end solution by automating feature engineering, and also by establishing context within receptive fields circumventing the effect of salt-and-pepper noise. However, deep learning based supervised methods in remote sensing image analysis suffers due to lack of large and balanced training dataset which necessitates an approach or framework that can be trained and tested using limited training data.

Our proposed segmentation framework classifies pixels after transforming them to a new embedding vector in such a way that they encode contextual information from larger surrounding pixels (receptive field) of input image and also follow a pattern specific to an objective. The pixel transformer, core of this research, is the U-Net network, which generates a prediction image of specified depth equal to the dimension of pixel embedding vector. Network training, motivated by Siamese concept, and contrastive loss ensures to transform the pixels such that similar pixels are projected close together and dissimilar ones are far part. The loss is calculated from randomly selected similar / dissimilar pixel pairs from U-Net predictions in a batch; moreover, the contracting path in U-Net takes care of establishing the contextual information from larger surroundings pixels (receptive field). Another pixel transformer based on contracting path of U-Net as backbone model, is also trained using pairs of subset images evolved around randomly selected positions corresponding to each pair of label images. A shallow FCN to be used a pixel classifier model.

## II. RELATED WORK

Researchers have made several attempts to address class imbalance problem during training CNN models. A single-stage dense detector model (RetinaNet) is trained with Focal Loss to achieve the performance of a two-stage object detection (R-CNN) (Lin T. Y. et. al., 2018). Usage of Dice loss have improved the performance on many natural language processing (NLP) tasks (i.e., part of speech tagging, named entity recognition etc.) having severe data imbalance issue (Li X et. al., 2020). A combination Dice and Focal Loss have been found to boost the performance of U-Net model for SAR image segmentation. However, it has been observed during CNN training that Dice score function does not take advantage of inter-class relation or multi-scale information (Fidon et al., 2017).

Vision Transformers also suffer from class imbalance problem as they recognize dominant classes with lower error. Learn imbalanced data with Vision Transformers (LiVT) consisting of Masked Generative Pretraining (MGP) and Balanced Fine Tuning (BFT) is proposed to address overwhelming of minority datasets in recognition by Vision Transformers (ViTs) (Xu et al., 2023). Wang et al. proposed adding a lightweight decoder, using prompt tuning, and applying techniques like Balanced SoftMax to improve performance of Performance of Vision Language Models (VLM) in predicting minority classes, having skewed distribution of classes in training dataset (Wang et al., 2023).

Training data scarcity still remains another challenge to train a generalized deep learning model. U-Net model outperformed the sliding-window convolutional network for segmentation of neuronal structures in electron microscopic stacks, when trained using data augmentation (Ronneberger, O., 2015). But image augmentation cannot be an alternate to limited SAR training data as this cannot simulate distortions like layover, foreshortening and shadow, caused by side-looking geometry of SAR and topographic relief. A review shows that various DL techniques can improve model generalisability and transferability affected by small data problem, which is quite common (Safonova A. et. al., 2023). To address the effect of class imbalance, in automatic segmentation of white matter hyperintensities (WMHs), Mac et al. has trained a U-Net style encoder-decoder neural network utilizing a Siamese network as an auxiliary loss function, in which the L2 loss is calculated using the feature vectors, obtained by passing ground truth and U-Net prediction mask coupled with input image through pretrained VGG16 model (Mac et al. 2020). The framework follows the architecture of GAN (Goodfellow et al., 2014), in which the generator consists of U-Net style model; whereas the discriminator consists of a Siamese network.

## III. METHODOLOGY

Our proposed segmentation framework, first uses deep learning techniques to transform pixel vectors (i.e., backscattering) so that similar pixels are placed close together and dissimilar ones far apart followed by pixel classification using shallow dense network. We devised two separate deep learning approaches of pixel transformation; (A) a shared network, consisting of only encoder of U-Net model as shown in Fig. 1 with four residual blocks, is trained on set of similar and dissimilar subset of image pairs using Siamese concept, (B) a U-Net model (Fig. 1), trained on set of similar and dissimilar pixel vectors randomly selected from its prediction images. Models are trained with very small amount of data using contrastive loss, defined as:

$$\mathcal{L} = \frac{1}{2}(y * D^2 + (1 - y) * \max(0, m - D)^2) \qquad (1),$$

where, y is the label indicating whether the inputs are similar (1) or dissimilar (0), $D$ is the Euclidean distance between the feature vectors of the two inputs, and $m$ is a margin parameter that defines the minimum distance for dissimilar pairs. It ensures to minimize and maximize the separation between similar and dissimilar pixels respectively. The pixel classifier uses is a fully connected network with single hidden layer, and is trained on transformed pixels.

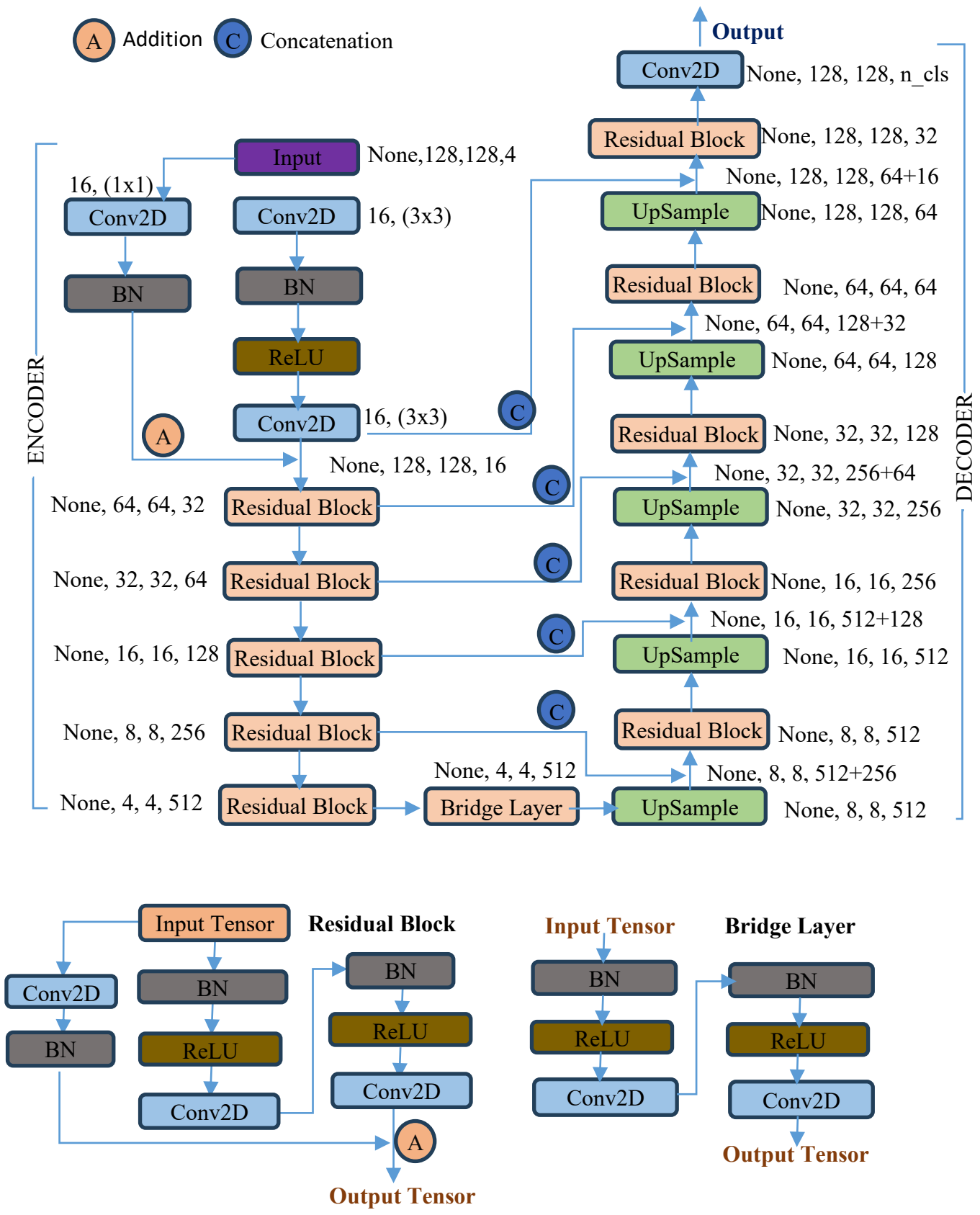

*Figure 1 Architecture of residual U-Net network and it’s building blocks.*

### *A. Method-A: Contrastive Encoder as Pixel Transformer*

The feature extractor model (Fig. 2), a Siamese network, consists of 4 residual blocks followed by an FCN having 10 output nodes and is trained with only 50,000 pair of subset images using contrastive loss. Input image pair is constructed by randomly selecting two positions in two input images (one in each) and extracting sub-images (of size 7x7) around them, whereas their similarity is determined from the corresponding ground truth class values at those specified positions. The process is repeated to construct training image pairs from all possible pair of input images such that the positions are evenly distributed in each image. The sample size of 50,000 is considerably less as compared to the total pixels count of (11781 x 9851). The model is trained in a batch of size 16 such subset of image pairs for 50 iterations using RMSProp optimizer and contrastive loss. This trained model is used to generate discriminative feature vector of each backscatter image pixel by considering small subset image around them; which are then used to train pixel classifier. Pixel classifier, a shallow network consists of single hidden layer, is trained on 1,00,000 transformed pixels for 50 iterations using Adam optimizer and categorical cross-entropy loss. During inference, each pixel is transformed considering 7x7 sub-image around it and then assigned a class value.

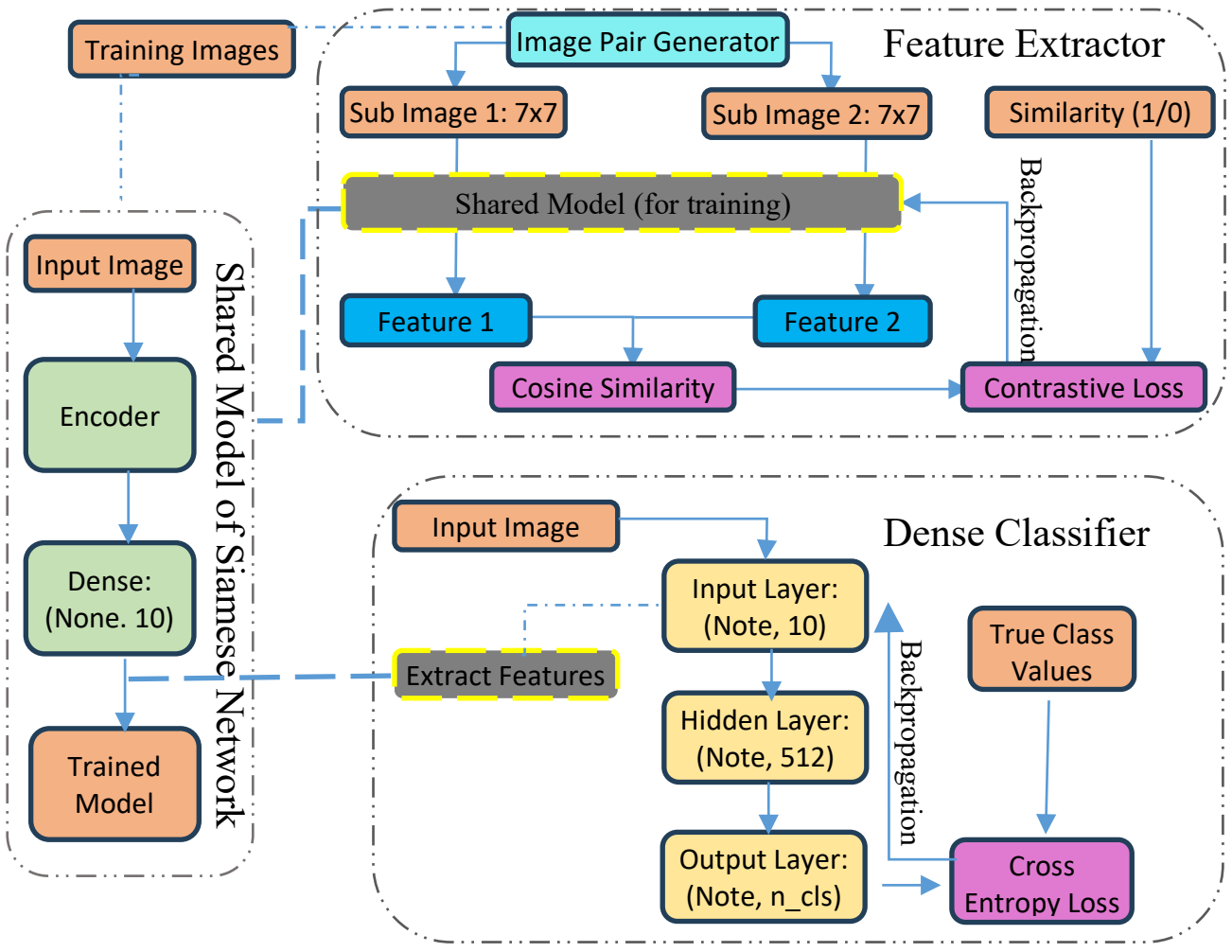

*Figure 2 Proposed semantic segmentation model architecture based on (i) Siamese network as feature extractor and (ii) Dense network as classifier.*

### *B. Method-B: Contrastive U-Net as Pixel Transformer*

The pixel transformer model called ResUNet-en, is built over ResUnet (Zhengxin Zhang; Qingjie Liu; Yunhong Wang, 2018), by introducing an extra residual CNN block in the encoder to downscale the image and a corresponding upscaling network in decoder. Model (Fig. 1) contains 5 residual blocks, and each block halves the spatial dimension; this requires the training batch to have a minimum spatial dimension of 32 x 32 (i.e., $2^5 = 32$). Unlike traditional U-Net model, the number of filters in last 2D convolutional layer is set to an arbitrary number (i.e., 10 in this case) representing the dimension of the new pixel embedding vector instead of a number equal to number of classes in training samples. A custom loss function is implemented by manipulating TensorFlow computation graph to calculate loss using set of similar / dissimilar pixel pair; where a pair refer to pixels collected at random positions from two different prediction images in a batch (one from each image) and its similarity (1 or 0) is derived from their class values at corresponding positions in label images. Fig. 3 illustrates the custom loss computation approach. The complete set of training pixel pairs is constructed by first, selecting $N(= 16000)$ pair of positions across each possible pair of label images (of size 128x128) from the batch of 16 images and then fetching the pixel values at these positions in corresponding prediction images. For example, if the batch contains 4 input and 4 corresponding label images; and there are 3 labels in each label image, then there would be $3^2 = 9$ possible combinations of label pairs from each of $4^2 = 16$ possible label image pair; leading to a total $16000 * 3^2 * 4^2$ point pairs. Feature extractor model is trained for 50 iterations with RMSprop optimizer, whereas the pixel classifier is trained for 25 iterations.

The training mechanism ensures the model to learns the concept of transforming input image such that pixels from different class are well separated, and from same class are almost similar. Finally, transformed pixel vectors are classified using trained classifier. The classification result is assessed for Accuracy, Precision, Recall, and F1-Score, which are calculated from true positive (TP), true negative (TN), false positive (FP) and false negative (FN), as below.

$$accuracy = (TP + TN)/(TP + TN + FP + FN) \tag{2}$$

$$precision(P) = \text{TP/(TP+FP)} \tag{3}$$

$$recall(R) = TP/(TP + FN) \tag{4}$$

$$F1 - Score = 2 * P * R/(P + R) \tag{5}$$

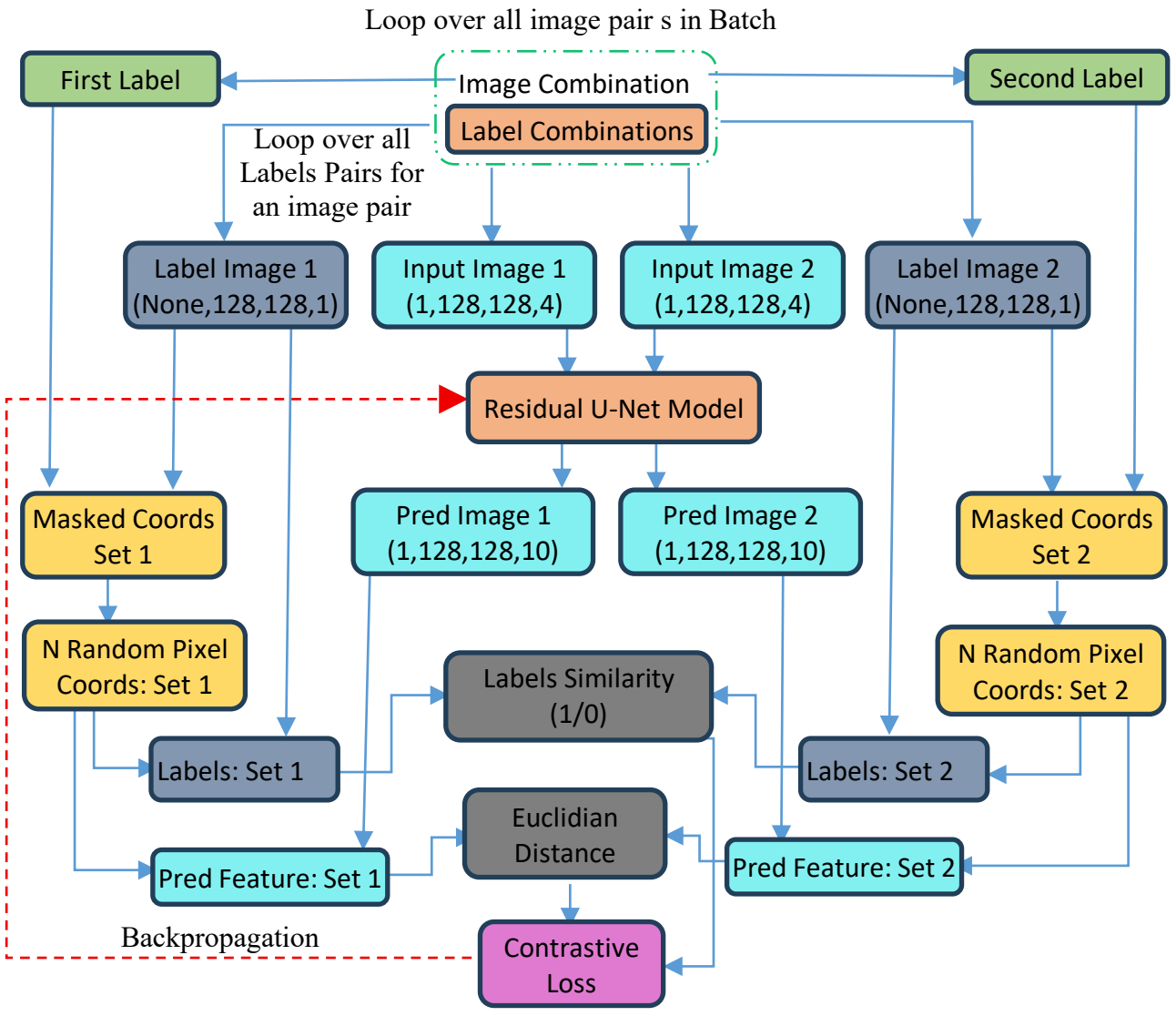

*Figure 3 Custom loss computation for Contrastive U-Net approach. Contrastive loss is computed on randomly selected pixel pairs.*

## IV. EXPERIMENTAL RESULTS

### *A. Dataset Preparation*

In this research, we have used fully polarimetric SAR image covering multiple glaciers i.e., Gepang Gath, Gepang Goh, Bugsubgang, Mulari Goh etc. in Himalayan region of Indian territory in the elevation range between 3000 - 6000 meter and extending between $32^0 26' 55.73'' N - 32^0 36' 39.44'' N \ and \ 77^0 7' 19.16'' E - 77^0 16' 59.02'' E$ . Gepang Gath glacier is a heavily debris-covered glacier, whereas Bugsubgang glacier is composed of perennial snow and firn; which fulfils our goal of developing model to segment debris-cover and clean-ice. SAR complex data containing both amplitude and phase is acquired by ALOS PALSAR at L-band (1–2 GHz) in each of four polarizations (i.e., HH, HV, VH, VV); where each scene represents a wide area of pixel dimension (22609 x 8048). We chose late summer (i.e., 14th October 2022) data because snow accumulation during winter melts off during summer season and the region is left with debris and perennial ice.

Raw SAR data is georeferenced and processed to generate scattering components i.e., surface, volume, and double bounce based on Pauli decomposition using SNAP tool. An open-source Ground truth dataset containing glacier zones of HKH (Hindu Kush Himalayan) is downloaded from International Centre for Integrated Mountain Development (ICIMOD, 2011) that is available as a georeferenced shapefile and generated by experts using more than 200 Landsat 7 ETM+ images of 2005 ± 3 years with minimum cloud and snow coverage. The shapefile is converted to ground truth mask image using QGIS tool. The study area images are extracted from the common overlap between original SAR scattering and ground truth mask. The elevation image corresponding to the study area is downloaded from OpenTopography using API endpoint. Three scattering components and elevation image is stacked to construct model input; however, label data is single layer mask image. Fig 4 illustrates the false colour composite, elevation and its corresponding ground truth mask image. Training dataset is constructed by splitting this study area image of size 9838 x 5180 into 128 x 128 non-overlapping patches. False colour composite is constructed by assigning surface, volume, even-bounce scattering to R, G, B channels respectively. Glacier regions are identified by colour tones and texture, i.e., yellowish represents ice and bluish green represents debris as well as steep ridges. However, a similar tone with slight variation is seen to represents entirely a different class. We trained both method A & B separately using this training data and the model is evaluated on smaller image subset (Fig. 6a), constructed from SAR scattering components and its corresponding elevation.

Training dataset contains pixels from background, debris-covered glacier, and clean-ice class and are in ratio $67:1:8$, which clearly shows highly imbalanced in nature, dominated by background, and debris-cover falls under minority class. Class-wise plotting of histogram (Fig. 5), confirms that there is a considerable amount of overlap in volume scattering values across classes. Similar overlap is observed in surface scattering and even-bounce scattering. This caused the normal classifier like maximum likelihood, dense neural network etc. not to produce satisfactory results.

## *B. Result Analysis*

Performance metrics like accuracy, precision, recall, and F1-score for both approaches are derived from inference result and are summarized in Table 1. For Method-A, prediction result shows that it classifies the background pixels with 0.79 F1-score, and ~70% accuracy. Recall from debris-covered glacier and clean-ice are 0.88 & 0.72 respectively indicates that very small number of pixels from these classes are being mis-classified into another class. This demonstrates that the model learns well for minority classes even if it is trained with a fixed receptive field of 7x7 and with ~15% of the of total pixels only. However, low precision describes that a large number of another class (background) pixels are incorrectly being classified to debris-covered glacier and clean-ice. The two major drawbacks of the model is analysed as (1) fixed receptive field of size 7x7, and (2) extremely slow in processing as it extracts a sub-image around each pixel to evolve features for classification. Increase in receptive field may require higher memory and processing time; and at the same time receptive field cannot be optimization to most effective size. Fig 6c illustrates segmentation using Method-A containing large number of incorrectly segmented pixels as compared to ground truth (Fig. 6b).

The classification result (Fig. 6d) based on proposed method (i.e., Method-B) demonstrates state-of-the-art performance for all the three classes background, debris-covered glacier, and clean-ice with F1-score of 0.9921, 0.9352, and 0.9524 and an overall accuracy of 99.1%. This method is fast to train & test as compared to the previous due to the fact that it calculates the contrastive loss from pair of feature vectors derived from activation maps, which are generated using single forward pass through the U-Net model. Inference result demonstrates that the model learns a concept of transforming pixels such that similar pixels remain close together and the dissimilar ones are far apart in new representation space.

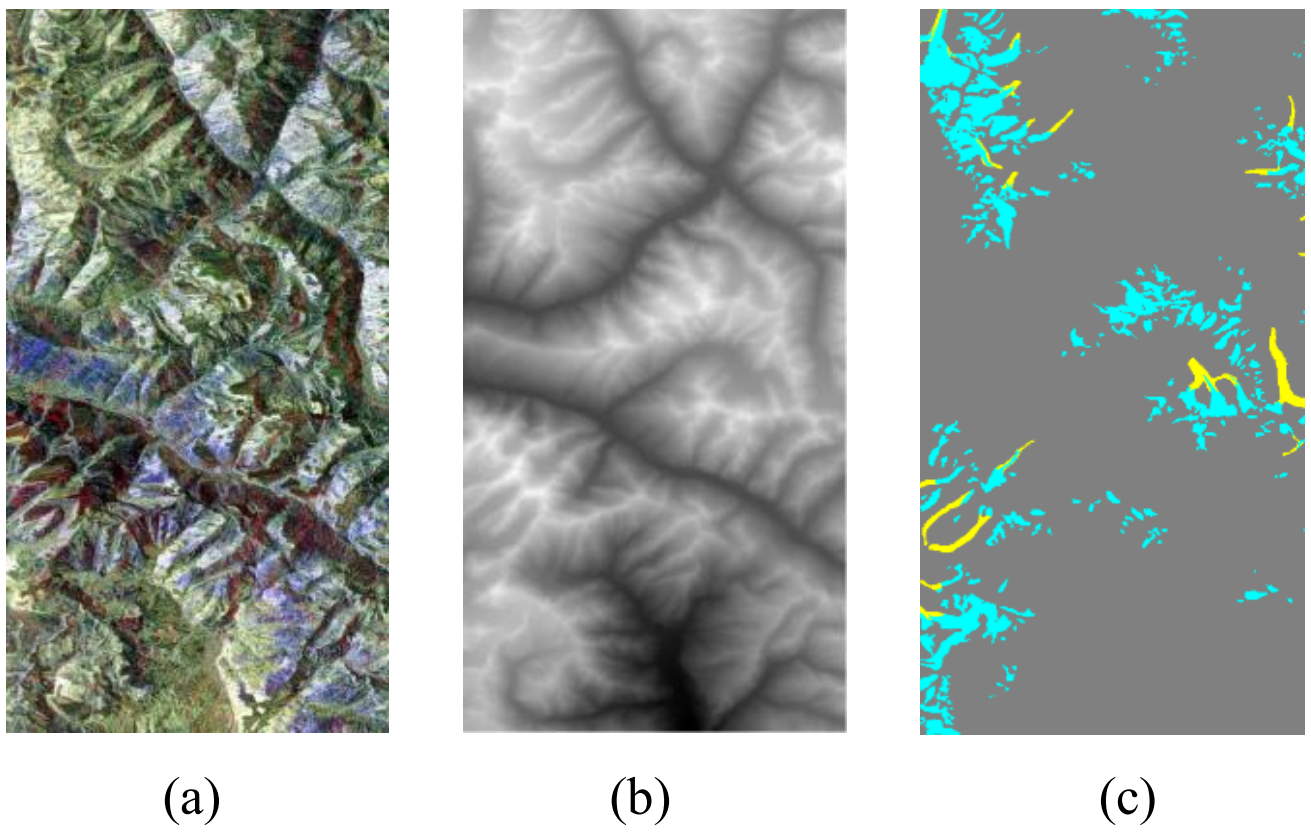

*Figure 4 Training images used in this study. (a) False color composite, (b) Elevation, (c) Ground truth mask image. Ground Truth shows clean-ice (Cyan), debris-cover (Yellow) and background (Gray).*

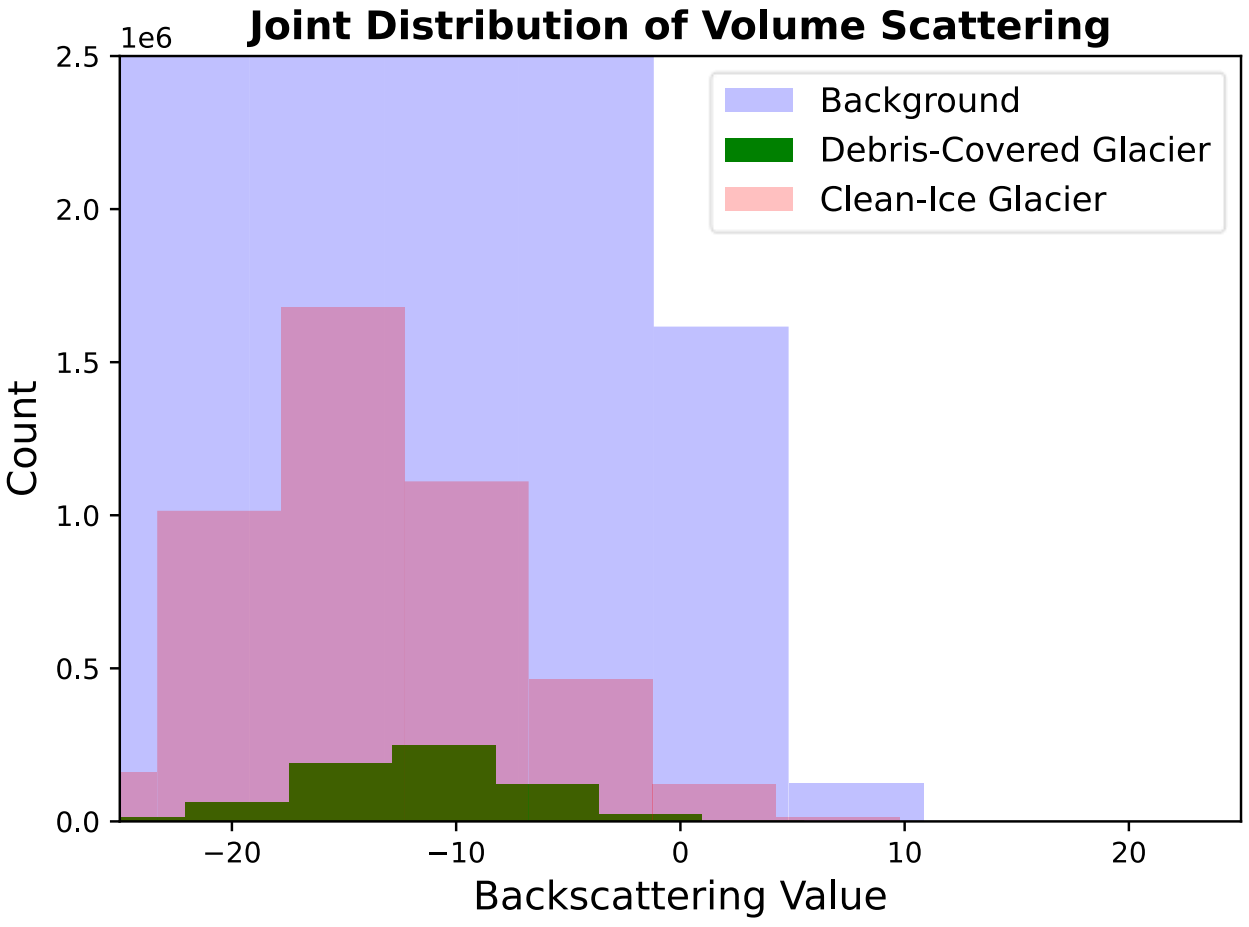

*Figure 5 Histogram distribution of three classes for various backscattering components shows overlap that represents low between-class variance.*

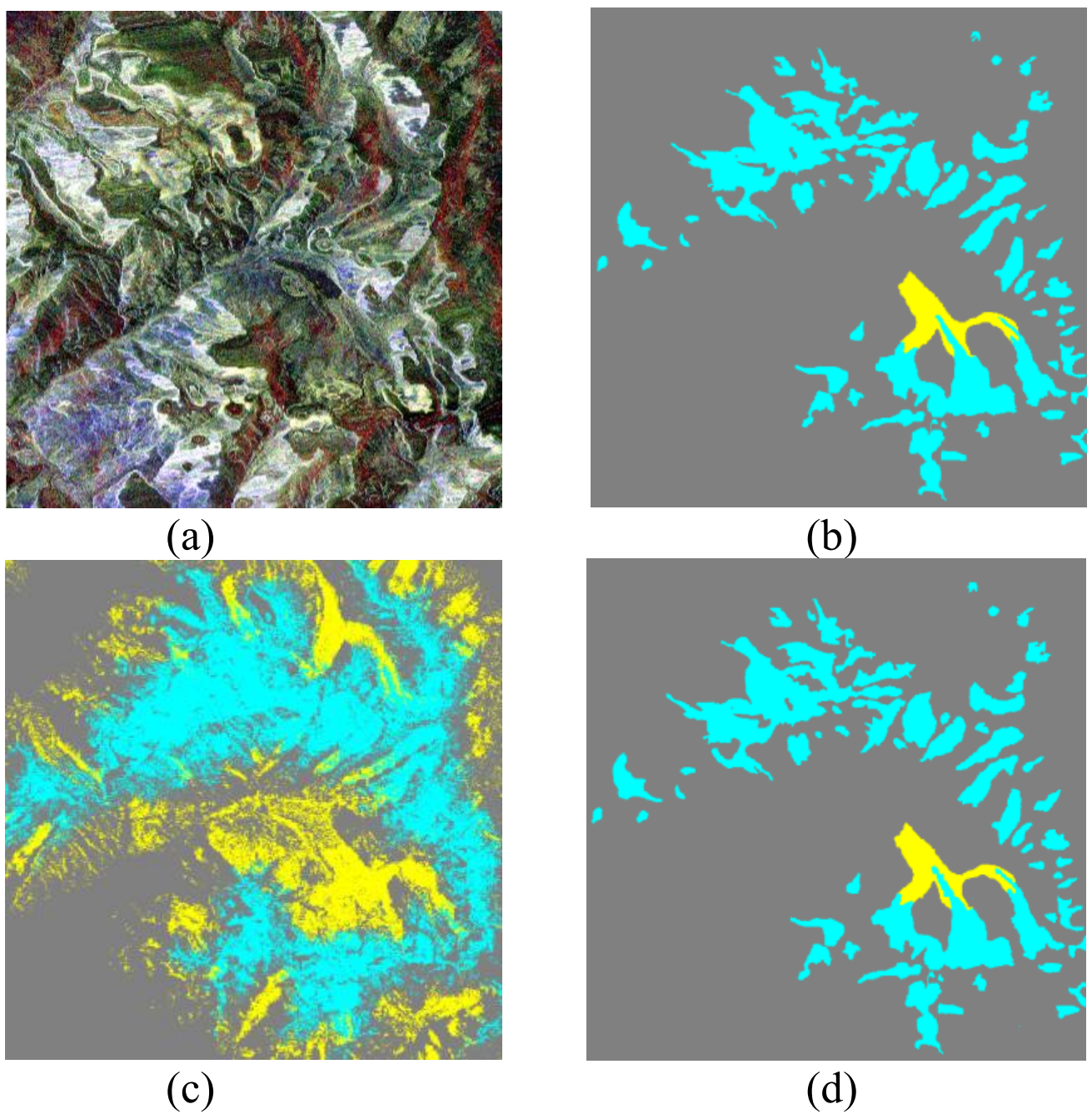

*Figure 6 A subset image used in model inference; (a) color composite, (b) ground truth, (c) segmentation using Method-A, (d) segmentation using proposed Method-B.*

| Model Evaluation Results | | | | |
|---|---|---|---|---|
| *Class* | *Accuracy* | *P* | *R* | *F1* |
| Method-A | | | | |
| Background | 0.6961 | 0.9558 | 0.6735 | 0.7902 |
| Debris | 0.8696 | 0.0793 | 0.8835 | 0.1456 |
| Clean-Ice | 0.7993 | 0.3791 | 0.7192 | 0.4965 |
| Method-B | | | | |
| Background | 0.9867 | 0.9933 | 0.991 | 0.9921 |
| Debris | 0.9984 | 0.9428 | 0.9277 | 0.9352 |
| Clean-Ice | 0.9868 | 0.9449 | 0.96 | 0.9524 |

*Table 1 Training output from Siamese style feature extractor, trained with image pair as well as pixel pairs and MLP classification of transformed features*

## V. CONCLUSION

This work is conducted based upon the assumption that real world data is skewed, imbalanced and there is a scarcity of good quality annotated data. We have tried to simulate the human way of learning from very limited dataset, firstly by choosing the model as U-Net that can handle the data complexity based varying receptive field; and secondly, by training the model weights by comparing the input examples. Method-A way of training the model using sub-image pairs has the potential to perform even when a small number of examples are used in training. Dataset. In future, the model to be tried with more number sub-image pairs and optimizing for its memory and processing time. At the same time, Method-B demonstrated superior result in semantic segmentation of Background, Debris-Covered Glacier, and Clean-Ice in SAR backscattering image. Further study to be performed on applying this method to any real-world challenge.

## ACKNOWLEDGMENT

The authors express their gratitude to the Centre of Studies in Resources Engineering at IIT-Bombay for providing the necessary infrastructure and laboratory facilities to support this research. We also extend our thanks to the International Centre for Integrated Mountain Development (ICIMOD) for granting access to the Ground Truth Land Cover Dataset of Glacier for the Hindu Kush Himalaya. Finally, the authors thank the anonymous reviewers for their constructive comments and suggestions, which significantly improved the quality of this manuscript.